\documentclass[letterpaper, 10 pt, conference]{ieeeconf}  
\usepackage{amsmath}
\usepackage{amssymb}
\usepackage{booktabs}
\usepackage{graphicx}
\usepackage{enumerate}
\usepackage{cuted}
\usepackage{capt-of}
\usepackage{url}

\IEEEoverridecommandlockouts                              

\title{\LARGE \bf
CURRY: A Vision-Conditioned Residual Learning Framework for Agile Whole-Body Loco-Manipulation
}

\author{
    Zhixing Zhang$^{*}$,
    Yinhuai Wang$^{*,\dagger}$,
    Zixuan Zhuang,
    Yansong Zhang,\\
    Qihan Zhao,
    Jiayang He,
    Koukou Luo,
    Ping Tan$^{\dagger}$\\[5pt]
    The Hong Kong University of Science and Technology\\
    Shenzhen Loop Area Institute\\[3pt]
    {\small $^{*}$Equal contribution.
    $^{\dagger}$Corresponding authors.}\\[3pt]
    {\small Project Page:
    \url{https://terryzhang30.github.io/curry/}}
}

\begin{document}

\maketitle
\thispagestyle{empty}
\pagestyle{empty}

\begin{strip}
    \centering
    \includegraphics[width=\textwidth]{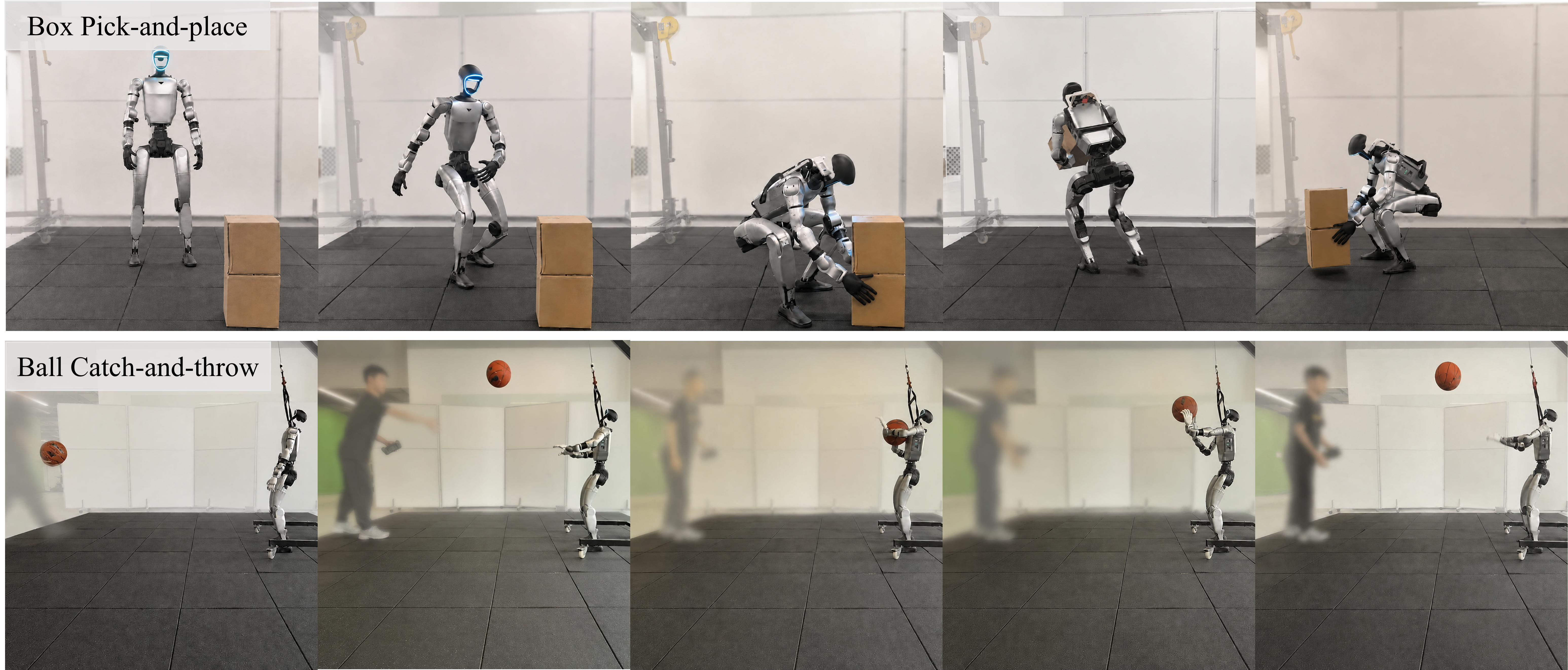}
    \captionof{figure}{Representative real-world demonstrations of CURRY, our vision-conditioned residual learning framework for agile whole-body loco-manipulation. By preserving a stable proprioceptive base policy and learning only vision-dependent residual action corrections from egocentric depth observations, CURRY enables a Unitree G1 humanoid to perform contact-rich and dynamic object interactions, including box pick-and-place and ball catch-and-throw.}
    \label{fig:real_world_result}
\end{strip}

\begin{abstract}
Humanoid loco-manipulation requires tightly coupling egocentric perception with balance-critical whole-body control. Existing approaches often learn complete pixel-to-action policies through computationally expensive visual reinforcement learning or policy distillation, or compress visual feedback into low-frequency motion commands that may respond slowly during dynamic interactions. To address these limitations, we present  \textnormal{CURRY}: a vision-\textnormal{C}onditioned resid\textnormal{U}al lea\textnormal{R}ning f\textnormal{R}amework for agile whole-bod\textnormal{Y} loco-manipulation. It preserves a stable proprioceptive base policy and learns only the vision-dependent action corrections required for interaction. Our framework follows three stages. First, an object-free base policy is trained to track reference whole-body motions. Second, an object-aware teacher policy learns interaction skills using privileged object states. Third, the two policies are queried at matched teacher-visited states, and their action discrepancy is used to supervise a residual policy through behavior-cloning. The residual policy predicts action corrections from proprioception and egocentric depth observations. The proposed framework is evaluated on pick-and-place, catch-and-throw, and single-hand dribbling tasks. We evaluate all three tasks in simulation and successfully deploy pick-and-place and catch-and-throw on a real Unitree G1 humanoid. Experimental results demonstrate that our framework enables a control frequency at 50 Hz using 224$\times$224 depth observations, allowing it to handle diverse and highly dynamic tasks. It further outperforms strong baselines, achieving higher task success rates and greater training efficiency.
\end{abstract}

\section{Introduction}

Humanoid loco-manipulation requires robots to coordinate perception, balance, locomotion, and object interaction within a unified whole-body control loop. Unlike conventional locomotion~\cite{chen2025gmt},\cite{liao2025beyondmimic},\cite{ze2025twist},\cite{peng2018deepmimic},\cite{11127524},\cite{11127605},\cite{11128333},\cite{yang2026omniretargetinteractionpreservingdatageneration},\cite{lin2025hzerocrosshumanoidlocomotionpretraining},\cite{ji2025exbody2advancedexpressivehumanoid}, object-centric tasks tightly couple egocentric perception with contact-rich motions of the arms, torso, and legs. This coupling makes visual loco-manipulation particularly challenging: perception errors can directly affect balance-critical commands, while imperfect body motion can further degrade visual observations and contact execution.

Recent approaches to visual humanoid loco-manipulation can be broadly divided into three categories. The first directly integrates high-frequency visual observations into low-level whole-body policies, enabling closed-loop responses to object and environment changes \cite{yin2025visualmimic},\cite{he2026viral},\cite{xue2026opening},\cite{li2026vaic},\cite{xie2026grail}. Although effective, these methods often require task-specific optimization or
computationally expensive Reinforcement Learning (RL)~\cite{Sutton1998} over high-dimensional visual
observations. The second adopts hierarchical fast-slow architectures, in which a high-level low-frequency motion planner generates motion commands that are executed by a high-frequency low-level controller or motion tracker \cite{yu2026oasis},\cite{zheng2026motionwam},\cite{demohlm},\cite{zhao2026halomi},\cite{nai2026humanoid}. Such architectures improve modularity and semantic reasoning, their intermediate command interfaces may discard the high-frequency corrections required during contact-rich interaction, limiting their ability to handle highly dynamic interaction tasks. The third decomposes control across upper and lower body modules \cite{gu2026refinedp},\cite{lee2025stageact},\cite{wei2026psi0},\cite{shi2026egohumanoid}. While this decomposition simplifies optimization, it can restrict whole-body coordination when the legs, torso, and arms must jointly respond to object geometry and contact dynamics. Orthogonal to the above architectural categories, ResMimic~\cite{zhao2025resmimic} adopts a residual learning idea closely related to ours. However, its residual is conditioned on explicit object states using MoCap data. 

Despite the architectural differences described above, these approaches share a common limitation:
they typically use vision to relearn, restructure, or decompose a substantial portion
of the whole-body controller. What remains missing is an efficient mechanism for injecting
object-centric visual feedback into an existing whole-body policy without relearning
its nominal locomotion capabilities, compressing visual feedback into low-frequency
commands, or separating the body into independently controlled modules.

Motivated by this observation, we formulate egocentric vision as a residual corrector over a stable humanoid proprioceptive base policy. Rather than learning a visual policy that directly predicts the complete whole-body action, we retain a proprioceptive base policy and learn only the object-dependent action correction. This separates two responsibilities in end-to-end visuomotor learning: the base policy maintains nominal whole-body coordination, while the visual residual adapts that behavior to the current interaction geometry.

In this work, we propose CURRY, a vision-conditioned residual learning framework for agile whole-body loco-manipulation. Given a stable proprioceptive base policy and an interaction expert, we supervise a residual policy with their action difference under matched states. The residual policy maps egocentric depth and proprioception to an action correction, which is added to the base action during policy inference.

The primary contributions of our work are threefold:
\begin{enumerate}
    \item We formulate visual humanoid loco-manipulation as residual action learning over a stable proprioceptive base policy.
    \item We propose an efficient residual learning paradigm based on teacher-policy rollouts in simulation. The collected state-action pairs are converted into supervised residual targets, enabling direct imitation learning from high-resolution egocentric depth observations.
    \item The proposed framework is validated on a Unitree G1 both in simulation and real world across a diverse set of tasks, including ball picking, box placement, and highly dynamic interactions such as ball catching and passing, as well as one-handed dribbling.  
\end{enumerate}

\section{Related Work}

\subsection{Direct Perceptive Whole-Body Policies}

The first line of work directly integrates visual observations and
proprioception into policies that output joint-level whole-body actions.
VIRAL~\cite{he2026viral} and DoorMan~\cite{xue2026opening} train privileged RL
teachers and distill them into egocentric pixel-to-action policies, enabling
closed-loop sim-to-real control. VAIC~\cite{li2026vaic} combines depth and
proprioceptive history to infer object-dependent interaction states and
generate full-body actions, while GRAIL~\cite{xie2026grail} scales this paradigm
using interaction data synthesized from 3D assets and video priors. Although
reactive, these methods generally require task-specific teachers, reward
engineering, or large-scale visual policy distillation. In contrast, our
method retains an existing proprioceptive controller and learns only the
vision-dependent correction to its nominal action.

\subsection{Hierarchical Visual Planning and Motion Tracking}

A second line of work separates visual reasoning from dynamically stable
execution. VisualMimic~\cite{yin2025visualmimic} generates task-relevant body
keypoints from depth observations and executes them with a motion
tracker. DemoHLM~\cite{demohlm} and OASIS~\cite{yu2026oasis} improve data scalability by
generating visuomotor supervision in simulation. DemoHLM augments simulated
demonstrations across object configurations and learns low-frequency manipulation
commands by behavior-cloning (BC)~\cite{Zhao-RSS-23,chi2025diffusion}, while OASIS collects and re-renders simulated interaction trajectories
to train a flow matching planner~\cite{lipman2023flow} that predicts short-horizon whole-body motion chunks. These
commands or motion chunks are then tracked by high-frequency whole-body
controllers. HALOMI~\cite{zhao2026halomi} similarly
predicts head and hand targets and executes them through a
manifold-constrained whole-body controller. MotionWAM~\cite{zheng2026motionwam}
further introduces a world action model (WAM) that drives autonomous humanoid loco-manipulation from a single egocentric camera and uses SONIC~\cite{luo2025sonic} as the motion tracker to execute the generated whole-body motions, whereas REFINE-DP~\cite{gu2026refinedp} jointly optimizes a high-level planner and an RL-based low level loco-manipulation controller. These architectures improve modularity and scalability, but their reliance on computationally heavy, low-frequency planners can limit real-time responsiveness. The resulting motion commands or trajectory chunks may be too slow to capture the rapid visual corrections required in highly dynamic contact-rich interactions. In contrast, our residual policy injects vision-conditioned corrections directly into the whole-body action at the control level.

\subsection{Body-Decomposed Loco-Manipulation Control}

A third line of work separates manipulation and locomotion across different
action spaces or controllers. StageACT~\cite{lee2025stageact} predicts
upper-body action chunks together with a separate locomotion command. To bridge the human--robot embodiment gap, EgoHumanoid~\cite{shi2026egohumanoid} aligns visual viewpoints through depth-based reprojection and inpainting, while representing upper-body actions as 6-DoF delta end-effector poses and lower-body motions as discrete locomotion commands. WholeBodyVLA~\cite{jiang2025wholebodyvla}
decodes a unified visual latent into upper-body joint actions and lower-body
locomotion commands. Such decompositions simplify training and allow the reuse
of stable locomotion controllers, but may restrict coordinated responses in
which the legs, torso, and arms must jointly adapt to object geometry and
contact dynamics.

\section{Method}

We formulate whole-body humanoid loco-manipulation as Markov Decision Process (MDP)
$\mathcal{M}=\langle
\mathcal{S},
\mathcal{A},
\mathcal{T},
\mathcal{R},
\gamma
\rangle$,
where $\mathcal{S}$ and $\mathcal{A}$ are the state and action spaces,
$\mathcal{T}$ is the transition dynamics, $\mathcal{R}$ is the reward
function, and $\gamma\in[0,1)$ is the discount factor. At time $t$, the full
state is $s_t=(o_t^{\mathrm{prop}},o_t^{\mathrm{depth}})$, comprising (i) robot proprioception
$o_t^{\mathrm{prop}}$, and (ii) egocentric depth image $o_t^{\mathrm{depth}}$.
The action $a_t\in\mathbb{R}^{29}$ specifies normalized joint-position
offsets that are converted to target joint angles and executed by a
low-level PD controller. With $r_t=\mathcal{R}(s_t,a_t)$, the control
objective is
\begin{equation}
    \max_{\pi}\;J(\pi)
    =
    \mathbb{E}_{\pi,\mathcal{T}}
    \left[
        \sum_{t=0}^{T-1}\gamma^t r_t
    \right].
    \label{eq:mdp_objective}
\end{equation}

\subsection{Three-Stage Residual Learning Framework}

\begin{figure*}[t]
    \centering
    \includegraphics[width=\textwidth]{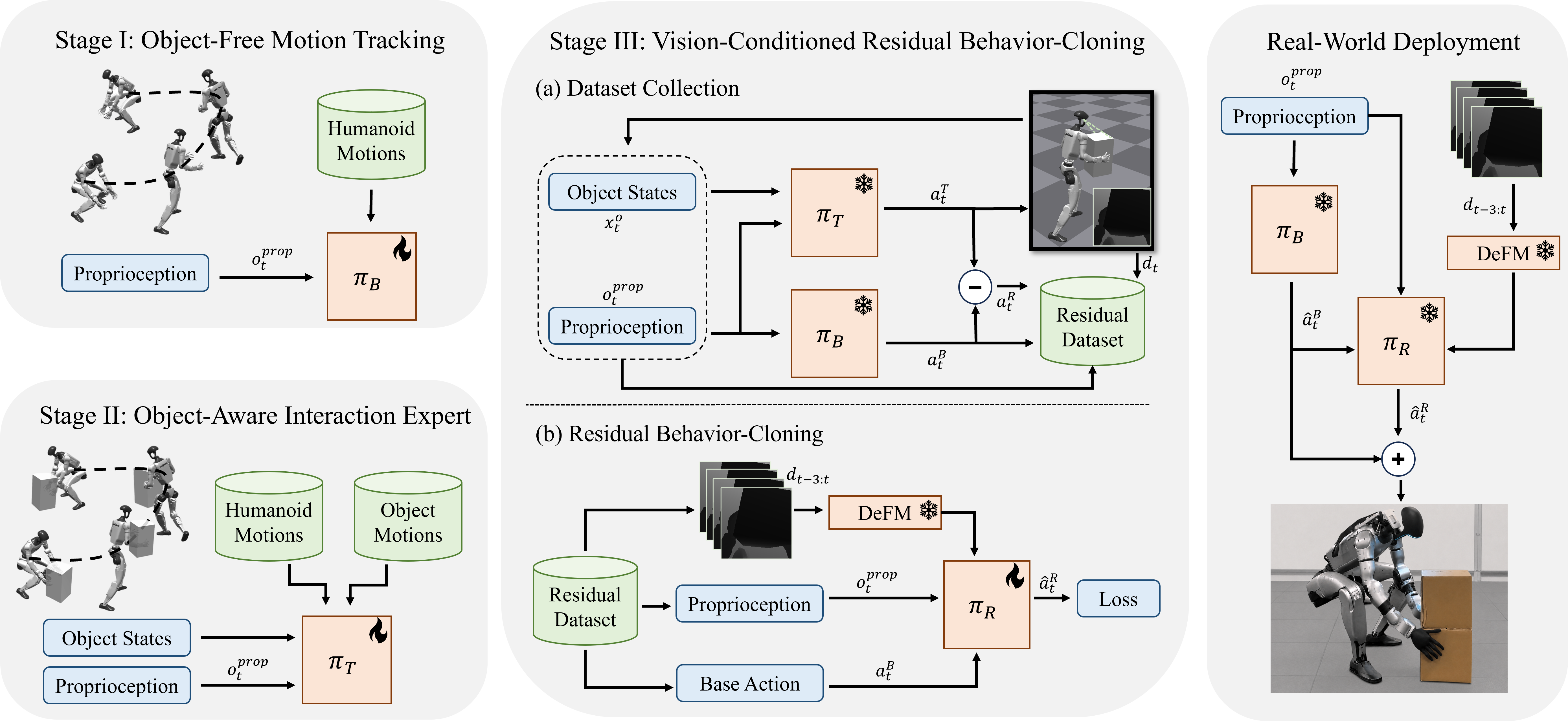}
    \caption{Overview of our framework. (1) an object-free motion tracking base policy $\pi_B$ is trained on the humanoid reference motions in Stage I. (2) an object-aware interaction expert teacher policy $\pi_T$ is trained on the humanoid reference motions and object reference motions in Stage II. (3) Dataset that captures the discrepancy between the base policy $\pi_B$ and the teacher policy $\pi_T$ is first collected in simulation in Stage III. Then the residual policy is trained on the dataset through behavior-cloning. (4) The trained policy is deployed in the real-world directly without further adaptation.}
    \label{fig:real_robot_box}
\end{figure*}

As shown in Fig.~\ref{fig:real_robot_box}, our framework follows a progressive learning process from basic whole-body
motion tracking to object-aware interaction control. In the first stage, an
object-free base policy $\pi_{B}$ learns the underlying balance,
coordination, and reference motion patterns using only proprioceptive
tracking information. In the second stage, an object-aware teacher policy
$\pi_{T}$ extends these motion capabilities to humanoid--object interaction
by incorporating privileged object states. The third stage then learns the
action discrepancy between the two policies from egocentric visual
observations through behavior cloning, thereby transferring the object-dependent interaction
corrections to a deployable residual policy $\pi_{R}$ without requiring
additional online RL.

\subsection{Stage I: Object-Free Motion Tracking}

We train the motion tracking base policy $\pi_B$ on the humanoid reference motions
produced by XGen in HumanX~\cite{wang2026humanx},\cite{wang2023physhoi},\cite{yu2025skillmimic},\cite{wang2025skillmimic},\cite{lau2026switch},\cite{yu2026omnicontact}. We denote the dataset by
\begin{equation}
    \begin{aligned}
        \mathcal D_r
        &=
        \{{\tau}_n^r\}_{n=1}^{N},
        \\
        {\tau}_n^r
        &=
        \left(
            \{{\xi}_{n,t}^r\}_{t=1}^{T_n},
            f_n
        \right),
        \\
        {\xi}_{n,t}^r
        &=
        \left[
             x_{n,t}^{\mathrm{root},*},
             R_{n,t}^{\mathrm{root},*},
             q_{n,t}^{*}
        \right],
    \end{aligned}
    \label{eq:reference_dataset}
\end{equation}
where $N$ is the number of clips, $T_n$ is the length of clip $n$, and
$f_n$ is its sampling frequency. At frame $t$,
$x^{\mathrm{root},*}\in\mathbb{R}^3$ and
$R^{\mathrm{root},*}\in\mathrm{SO}(3)$ are the reference root
translation and orientation, and $q^{\mathrm{*}}\in\mathbb{R}^{29}$ contains the
reference joint angles.

The deployable actor observation is
\begin{equation}
    \begin{aligned}
        o_t^{\mathrm{prop}}
        &=
        [
            \,\omega_t^{root},
            g_t,
            q_t,
            \dot q_t,
            a_{t-1},
            e_t^{\mathrm{PD}},
            h_t^{(4)}\,
        ],
        \\
        h_t^{(4)}
        &=
        [
            \omega_t^{root},
            g_t,
            q_t,
            \dot q_{t},
            a_{t}
        ]_{t-4:t-1},
    \end{aligned}
    \label{eq:base_observation}
\end{equation}
where $\omega_t^{\mathrm{root}}$ is root angular velocity, $g_t$ is projected gravity,
$q_t$ and $\dot q_t$ are current joint angles and velocities,
$q_t^{\mathrm{cmd}}$ is the commanded joint target, and
$e_t^{\mathrm{PD}}=q_t^{\mathrm{cmd}}-q_t$ is the PD position error;
$a_{t-1}$ is the previous action and $h_t^{(4)}$ concatenates the four
preceding proprioceptive samples. Scene objects and cameras are disabled in this stage.

The base reward $r_t^B$ contains motion-tracking term and regularization
term
\begin{equation}
    r_t^{\mathrm{B}}
    =
    r_t^{B_\mathrm{track}}
    +
    r_t^{B_\mathrm{reg}}.
\end{equation}
With $\theta_B$ denoting the base-policy parameters, standard
PPO~\cite{schulman2017proximal} optimizes
$\theta_B^*=\arg\max_{\theta_B}
\mathbb{E}[\sum_t\gamma^t r_t^B]$,
yielding 29-DoF normalized joint-position offsets action
$a_t^B\sim\pi_B(\cdot\mid o_t^{\mathrm{prop}})$.

\subsection{Stage II: Object-Aware Interaction Expert}

XGen further augments each ${\tau}_n^r$ with an object trajectory
${\tau}_n^o=\{s_{n,t}^{o,*}\}_{t=1}^{T_n}$ and a reference contact
graph $\{c^*_{n,t}\}_{t=1}^{T_n}$. We define
$s_t^{o,*}=[
x_t^{o,*},
R_t^{o,*},
v_t^{o,*},
\omega_t^{o,*}
]$,
where the four terms are object position, orientation, linear velocity,
and angular velocity; $c^*_t\in\{0,1\}$ indicates reference contact
between the object and each interaction body.

With the proprioceptive information $o_t^{\mathrm{prop}}$ and privileged
object position $x_t^{o}$ obtained in simulator, the interaction teacher
policy $\pi_{T}$ outputs the 29-DoF normalized joint-position offsets
$a_t^T\sim\pi_T(
\cdot\mid o_t^{\mathrm{prop}},x_t^o
)$.

The interaction reward $r_t^{T}$ contains motion-tracking term,
regularization term and object interaction term
\begin{equation}
    r_t^{\mathrm{T}}
    =
    r_t^{T_\mathrm{track}}
    +
    r_t^{T_\mathrm{reg}}
    +
    r_t^{T_\mathrm{int}}.
\end{equation}

The base policy and teacher policy share the same training pipeline, reward formulation and domain randomization; training the teacher policy only requires adding the
object-interaction term, without redesigning the whole reward function. More
details can be found in Xmimic in HumanX.

\subsection{Stage III: Vision-Conditioned Residual Behavior-Cloning}

After freezing the base policy $\pi_B$ and the interaction teacher
$\pi_T$, we learn a residual policy $\pi_R$ on the state distribution
induced by $\pi_T$ in simulation. At each teacher-visited state, the two
policies are evaluated using
\begin{equation}
    \begin{aligned}
        a_t^T
        &\sim
        \pi_T(\cdot \mid o_t^{\mathrm{prop}},x_t^o),
        \\
        a_t^B
        &\sim
        \pi_B(\cdot \mid o_t^{\mathrm{prop}}),
        \\
        a_t^R
        &=
        \Delta a_t
        =
        a_t^T-a_t^B.
    \end{aligned}
    \label{eq:residual_target}
\end{equation}
The residual policy predicts $a_t^R$ from four-frame egocentric depth
$d_{t-3:t}$, proprioception $o_t^{\mathrm{prop}}$, and the current
base-policy action $a_t^B$:
\begin{equation}
    a_t^R
    \sim
    \pi_R
    \left(
        \cdot
        \mid
        o_t^{\mathrm{prop}},
        d_{t-3:t},
        a_t^B
    \right).
    \label{eq:residual_policy}
\end{equation}

\paragraph{Residual Dataset Collection}
\label{sec:residual_data}

We execute $\pi_T$ in simulation and query $\pi_B$ at every state visited
by the teacher. Consequently, $a_t^T$ and $a_t^B$ in
Eq.~\eqref{eq:residual_target} are evaluated at the same physical state,
while only $a_t^T$ is applied to the simulator.

At every control step during teacher-policy rollout, we obtain the current proprioceptive observation $o_t^{\mathrm{prop}}$ and privileged object state $x_t^o$, and render the
current depth image $d_t$ from the simulated head-mounted egocentric
camera. After collecting the observations, we query $\pi_T$ and
$\pi_B$, compute $a_t^R=a_t^T-a_t^B$, and record the corresponding sample.
The teacher action $a_t^T$ is then executed to advance the simulator to the
next state. This procedure is repeated until the episode terminates.

For the set of successful teacher episodes
$\mathcal I_{\mathrm{suc}}$, the residual dataset is
\begin{equation}
    \mathcal D_R
    =
    \bigcup_{i\in\mathcal I_{\mathrm{suc}}}
    \left\{
        \left(
            o_{i,t}^{\mathrm{prop}},
            d_{i,t-3:t},
            a_{i,t}^B,
            a_{i,t}^R
        \right)
    \right\}_{t=1}^{T_i}.
    \label{eq:residual_dataset}
\end{equation}
Here, $a_{i,t}^B$ is the base-policy action queried at the same
teacher-visited state and is stored as an additional input to the residual
policy. The privileged object state $x_t^o$ is excluded from the dataset,
so the object state must be inferred from depth.

\paragraph{Depth Visual Encoding and Residual Behavior Cloning}
\label{sec:depth_encoding}
\label{sec:residual_bc}

Let $\phi$ denote a frozen DeFM-ResNet18~\cite{patel2026defm}
encoder. The temporal depth feature is computed as
\begin{equation}
    V_t
    =
    \left[
        \phi(d_{t-3}),
        \phi(d_{t-2}),
        \phi(d_{t-1}),
        \phi(d_t)
    \right],
    \label{eq:temporal_depth_feature}
\end{equation}
where $[\cdot]$ denotes feature concatenation. The temporal feature is
projected into a compact visual representation $v_t$. The residual
predictor then fuses $v_t$ with the proprioceptive observation and the
current base-policy action to predict the residual:
\begin{equation}
    \hat{a}_t^R
    =
    \Delta\hat{a}_t
    \sim
    f_{\mathrm{MLP}}
    \left(
        \cdot \mid o_t^{\mathrm{prop}},
        v_t,
        \ a_t^B
    \right).
    \label{eq:residual_network}
\end{equation}

Although four consecutive depth frames are used as visual context, the
network performs single-step prediction: each input at time $t$ is
supervised only by the corresponding residual target
$a_t^R$. The projection module and residual MLP are trained
using the mean-squared error (MSE)
\begin{equation}
    \mathcal L_{\mathrm{BC}}(\theta_R)
    =
    \mathbb E_{\mathcal D_R}
    \left[
        \left\|
            \hat{a}_t^R-a_t^R
        \right\|_2^2
    \right].
    \label{eq:bc_loss}
\end{equation}
Detailed training parameters are reported in
Table~\ref{tab:stage3_configuration}.

At inference, the frozen base policy produces the object-independent action
\begin{equation}
    \hat{a}_t^B
    \sim
    \pi_B(\cdot \mid o_t^{\mathrm{prop}}).
    \label{eq:base_inference}
\end{equation}
Conditioned on this base action, the residual policy predicts the
vision-dependent correction:
\begin{equation}
    \hat a_t^R
    \sim
    \pi_R
    \left(
        \cdot \mid o_t^{\mathrm{prop}},
        d_{t-3:t},
        \hat a_t^B
    \right).
    \label{eq:residual_inference}
\end{equation}
Therefore, deployment requires only the frozen base policy $\pi_B$ and the
residual predictor $\pi_R$; neither the teacher policy $\pi_T$ nor the
privileged object state is used.

\begin{table}[t]
    \centering
    \caption{Hyperparameter for Residual Behavior-Cloning.}
    \label{tab:stage3_configuration}
    \resizebox{0.8\columnwidth}{!}{
        \begin{tabular}{lc}
            \toprule
            \textbf{Hyperparameter}
            &
            \textbf{Residual BC}
            \\

            \midrule
            Residual MLP hidden dims
            &
            [1024,512,256]
            \\
            Activation function
            &
            ELU
            \\
            Depth backbone
            &
            DeFM-ResNet18
            \\
            Depth backbone optimization
            &
            Frozen
            \\
            Depth input resolution
            &
            224$\times$224
            \\
            Depth output dim
            &
            128
            \\
            \bottomrule
        \end{tabular}
    }
\end{table}

\paragraph{Visual Randomization}
\label{sec:vision_sim2real}

Depth images generated by an ideal simulator are typically noise-free, whereas depth images captured by a real stereo camera contain
missing pixels, depth discontinuities, and range-dependent measurement
errors. A residual policy trained only with ideal simulated depth may
therefore overfit to simulation-specific visual observations and become
sensitive to real sensor artifacts. Following the depth-sensor modeling strategy of~\cite{sun2026now}, we apply stochastic corruption to the simulated depth image. 
Left--right consistency filtering is used to generate
structured invalid regions near occlusions and depth discontinuities. The
resulting depth is further augmented with range-dependent Gaussian noise
together with pixel dropout. Synthetic corruption is applied only during
simulation data collection.

\section{Experiments}

We conduct experiments to answer four questions:
\begin{itemize}
    \item \textbf{Q1: Can our method be directly applied to learn different tasks?}

    \item \textbf{Q2: Does the residual policy provide genuine object-aware
    corrections, rather than relying primarily on the Base Policy?}

    \item \textbf{Q3: Why should the visual controller predict residual actions
    instead of directly imitating whole-body actions, learning from visual
    reinforcement learning, or using DAgger?}

    \item \textbf{Q4: How do different visual backbones affect task performance
    under depth-based control?}
\end{itemize}

\subsection{Experimental Setup}

\begin{figure*}[t]
    \centering
    \includegraphics[width=\textwidth]{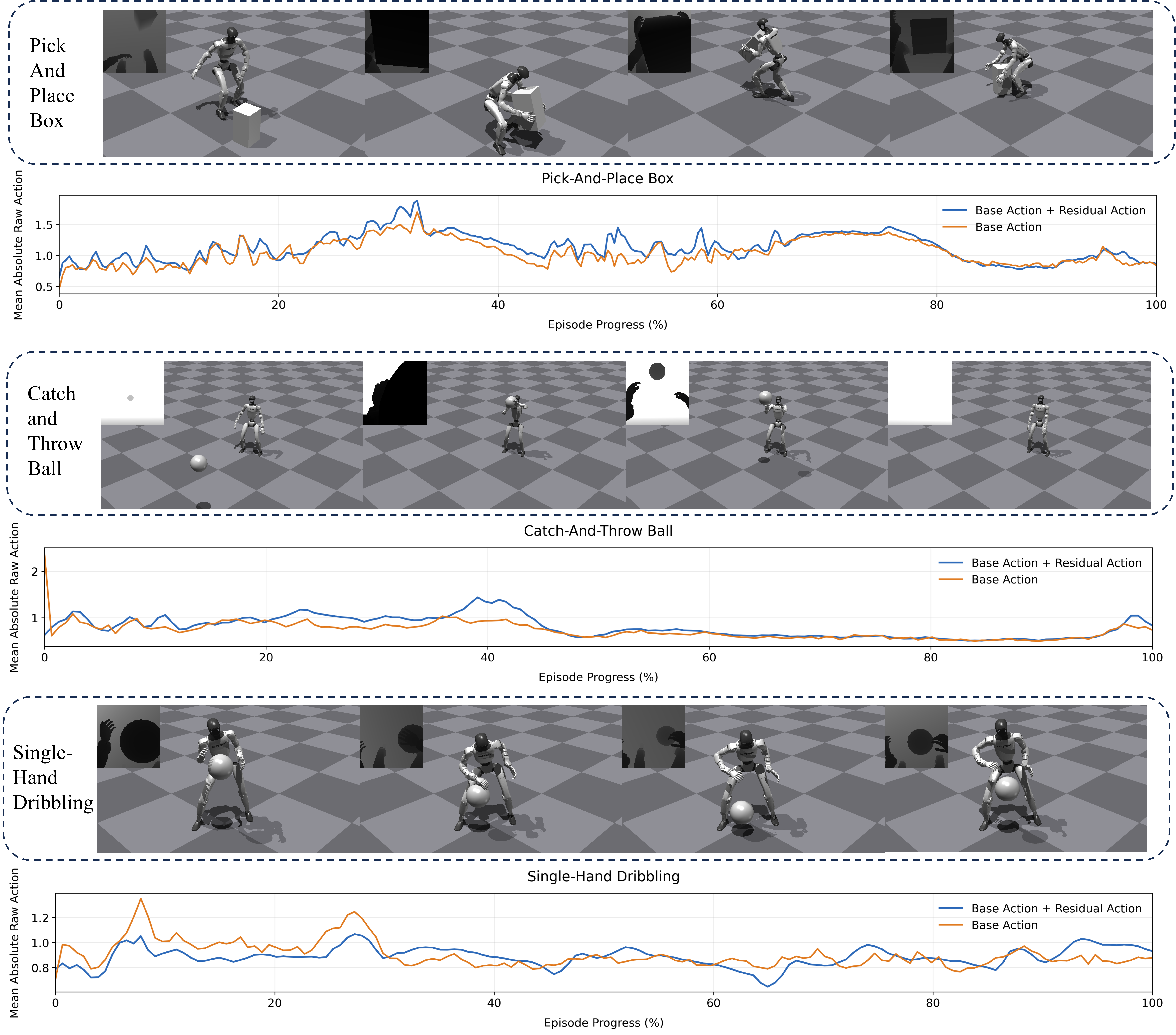}
    \caption{The simulation results for each task. Four key frames from each task and their corresponding egocentric depth images are included. The mean absolute raw action averaged over all 29 joints for the Base policy (Base Action) and the Visual Residual BC Policy (Base Action $+$ Residual Action) are shown.}
    \label{fig:simulation_result}
\end{figure*}

\subsubsection{Platform and Tasks}

We evaluate our method on the 29-DoF Unitree G1 humanoid. The experiments contain three whole-body loco-manipulation tasks that cover complementary visual-control challenges.
\emph{\textbf{Pick-and-Place Box}}--requires sustained contact, coordinated object
transport, and accurate placement. The box is randomly initialized within a 20 cm radius. Considered successful if the box is picked up and placed down.
\emph{\textbf{Catch-and-Throw Ball}}--emphasizes fast object perception, short-duration
contact, and precise action timing. Considered successful if the ball is catched and throwed back.
\emph{\textbf{Single-Hand Dribbling}}--requires periodic contact, estimation of ball
motion, and closed-loop correction after each bounce. Considered successful if the ball is dribbled for 5 consecutive times.
Together, these tasks range from relatively slow, contact-rich manipulation to highly dynamic object interaction.

\subsubsection{Baselines}

To evaluate both effectiveness and training efficiency, we compare our method with five representative and competitive baselines. For a fair comparison, the trained base policy and interaction teacher policy for each task are kept fixed during different visual-controller distillation training.

\begin{itemize}
    \item \textbf{Base:} The Base policy receives no visual or object information and directly tracks the reference human motion. It provides basic balance behavior but cannot react to deviations in the object state.
    \item \textbf{Teacher:} An object-aware policy trained with PPO using privileged object state. It serves as the performance upper bound and provides action supervision
    for the imitation-based methods.
    \item \textbf{Visual BC:} A direct whole-body imitation baseline that uses the same demonstrations, visual observations, backbone, and network capacity as our method, but directly predicts the complete 29-DoF action instead of the residual action through behavior-cloning.
    \item \textbf{Visual DAgger:} Following DAgger~\cite{ross2011reduction}, we iteratively roll out the current visual student, query the fixed teacher policy for complete action labels at student-visited states, and aggregate the newly collected samples with previous data to update the student.
    \item \textbf{Visual RL:} Following PHP~\cite{wu2026perceptive} and LadderMan~\cite{zhao2026laddermanlearninghumanoidperceptive}, a depth-conditioned student is trained using a joint DAgger--PPO objective. The fixed Teacher policy provides full-action targets on student-visited states, while PPO provides task-level feedback. The student predicts the complete 29-DoF action using only proprioceptive observations and depth images.
\end{itemize}

\subsubsection{Visual Backbones}

To study visual representation independently of the control decomposition, we
replace only the encoder of the Visual Residual BC policy while keeping all remaining
components fixed. We compare:
\begin{itemize}
    \item \textbf{DeFM-ResNet18:}
    A frozen depth-pretrained DeFM-ResNet18 followed by a trainable linear
    projection layer, used in our complete method.
    
    \item \textbf{ResNet18:}
    A frozen pretrained ResNet18~\cite{He_2016_CVPR} followed by an identically structured
    trainable linear projection layer, such that only the pretraining domain differs.
    
    \item \textbf{3-Layer CNN:} A lightweight three-layer convolutional network with global average pooling that is trained from scratch.
\end{itemize}

\begin{table}[t]
\centering
\caption{Task success rates of different methods and visual backbones.}
\label{tab:success_rate_comparison}
\resizebox{\columnwidth}{!}{%
\begin{tabular}{@{}lccc@{}}
\toprule
\textbf{Method / Backbone}
    & \multicolumn{3}{c}{\textbf{Success Rate (\%)}} \\
\cmidrule(lr){2-4}
    & \shortstack{\textbf{Pick \& Place}\\\textbf{Box}}
    & \shortstack{\textbf{Catch \& Throw}\\\textbf{Ball}}
    & \shortstack{\textbf{Single-hand}\\\textbf{Dribbling}} \\
\midrule

Teacher (Upper Bound)
    & 88.5 & 94.0 & 79.5 \\
Base
    & 0.0  & 0.0  & 0.0 \\
Visual BC
    & 79.5 & 94.0 & 49.0 \\
Visual RL
    & 0.0 & 0.0 & 0.0 \\
Visual DAgger
    & 60.0 & 93.0 & 22.5 \\
\midrule
ResNet18
    & 83.5 & 94.5 & 33.0 \\
3-layer CNN
    & 63.5 & 83.5 & 22.5 \\

\midrule
\textbf{Visual Residual BC (Ours)}
    & \textbf{86.0} & \textbf{95.5} & \textbf{50.5} \\

\bottomrule
\end{tabular}%
}
\end{table}


\subsection{Quantitative Results in Simulation}

All simulation experiments are conducted in Isaac Gym~\cite{makoviychuk2021isaac} using an NVIDIA GeForce RTX 4090 GPU. All the methods in each task are distilled from the same pretrained teacher policy. Both Visual BC and Residual BC are trained with 10,000 Teacher episodes collected with 1024 parallel environments. Visual RL and Visual DAgger are trained online with 512 parallel environments for 20 million environment steps per task. All policies are trained at a control frequency of 50 Hz. Camera's frame rate is set to 60 FPS.

\begin{itemize}

\item{\textbf{Q1: Can our method be directly applied to learn different tasks?}}
    As shown in Table~\ref{tab:success_rate_comparison}, using the same three-stage pipeline and Visual Residual BC architecture, our framework
    achieves $86.0\%$, $95.5\%$, and $50.5\%$ success across three tasks.
    The dribbling task achieves a success rate of only around 50\%, primarily due to the limited field of view (FOV) of the egocentric camera. When the ball moves outside the camera’s FOV, the visual policy can no longer observe its state, unlike the state-based Teacher policy. This perceptual limitation is the main cause of the performance gap.
    The overall performance demonstrates that the method can be applied without any task-specific redesign.

\item{\textbf{Q2: Is the residual policy effective?}}
    The Base policy achieves success rates of $0.0\%$, $0.0\%$, and $0.0\%$
    across three tasks. Adding the visual residual policy substantially improves the success rates to $86.0\%$, $95.5\%$, and $50.5\%$. The Base policy provides the reference
    whole-body motion and basic balance capability, but cannot adjust the hand
    position, contact timing, or interaction force according to the actual
    object state. As the plots shown in Fig.~\ref{fig:simulation_result}, the Visual Residual BC policy leverages visual observations to correct the actions generated by the Base policy, enabling precise and effective object interaction. The improvement therefore demonstrates that visual residual
    corrections are effective during successful object interaction.

\item{\textbf{Q3: Why Residual BC?}}
    Visual Residual BC improves over Visual BC by $6.5\%$, $1.5\%$, and $1.5\%$ across three tasks, and outperforms Visual DAgger by $26.0\%$,
    $2.5\%$, and $28.0\%$, respectively. Although the nominal success rates
    of Residual BC and Visual BC are close, their behaviors differ noticeably
    in sim-to-sim scenario, as the Visual BC policy has much lower success rate. This will be discussed in Section~\ref{subsec:Real-World}.
    Moreover, Residual BC requires only offline Teacher policy rollouts, whereas Visual
    DAgger and Visual RL require iterative online interaction and repeated Teacher policy queries. Visual DAgger and Visual RL repeatedly performs inference and optimization through the visual encoder during online rollouts. The relatively high-resolution depth observations (224$\times$224) and the large visual backbone introduce substantial computational overhead at each environment step, thereby reducing training efficiency. Consequently, under a fixed training budget and a limited number of optimization iterations, learning a stable and effective visuomotor policy becomes considerably more challenging. This optimization difficulty may account for the low success rates observed for Visual DAgger and Visual RL in our experiments.

\item{\textbf{Q4: How does the visual backbone affect performance?}}
    DeFM-ResNet18 achieves the highest success rate across all tasks. 
    Compared with ResNet18, it improves the three
    tasks by $2.5\%$, $1.0\%$, and $17.5\%$, respectively. The
    largest gain on Single-Hand Dribbling suggests that depth-pretrained features are
    particularly important for highly dynamic perception and interaction. 
    The performance of 3-layer CNN decreases consistently across all three tasks.
    Overall, depth-domain pretraining provides the strongest performance, especially for dynamic and contact-intensive tasks.
    
\end{itemize}

\begin{figure}[t]
    \centering
    \includegraphics[width=\columnwidth]{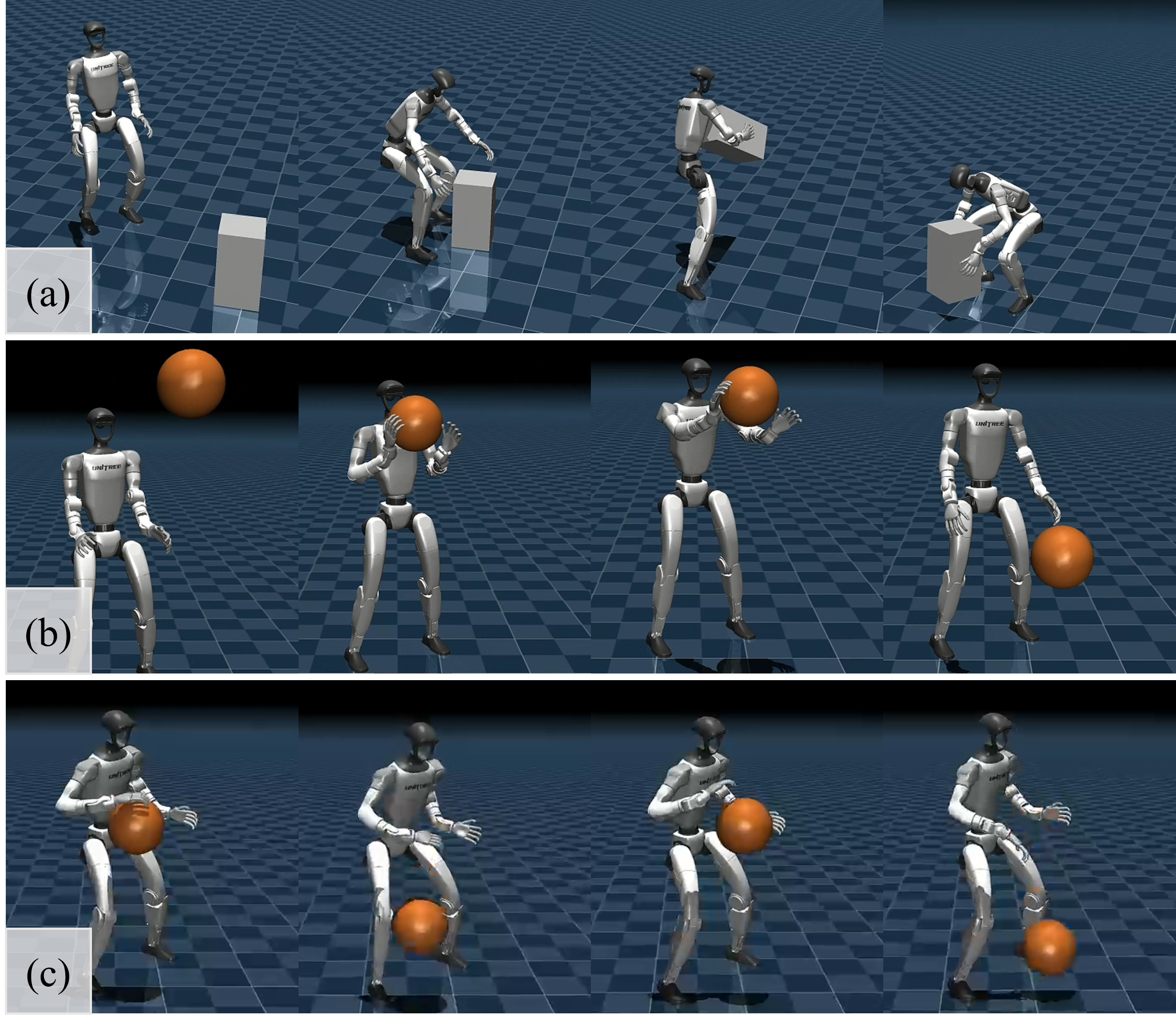}
    \caption{Simulation snapshots of three whole-body loco-manipulation tasks in MuJoCo: \textbf{(a)} box pick-and-place, \textbf{(b)} ball catch-and-throw, and \textbf{(c)} single-hand dribbling.}
    \label{fig:mujoco_result}
\end{figure}

\subsection{Sim-to-Sim Validation and Real-World Results}
\label{subsec:Real-World}

Before real-world deployment, we first conduct a sim-to-sim transfer evaluation in MuJoCo to assess the robustness of the learned policies under a different physics engine. As shown in Table~\ref{tab:real_world_results} and Fig.~\ref{fig:mujoco_result}, our Visual Residual BC policy maintains strong performance after being transferred from Isaac Gym to MuJoCo~\cite{todorov2012mujoco}, further validating the robustness and feasibility of the proposed framework. In contrast, although Visual BC achieves success rates comparable to Visual Residual BC in Isaac Gym, its performance degrades substantially in MuJoCo. This pronounced cross-simulator performance drop indicates limited robustness to changes in physical dynamics, suggesting that the direct Visual BC policy may overfit to simulator-specific characteristics of Isaac Gym.

Encouraged by the sim-to-sim transfer results, we directly deploy the trained policy on a Unitree G1 humanoid, where it runs stably at a control frequency of 50 Hz using only the onboard PC. Egocentric depth images are captured using the onboard Intel RealSense D435i camera at a resolution of 640$\times$480 and a frame rate of 60 FPS. The raw depth images are downsampled to 224$\times$224 before being fed into the visual backbone. As shown in Fig.~\ref{fig:real_world_result}, the G1 successfully picks up and relocates target boxes initialized within a 20 cm radius, and is also capable of repeatedly catching and throwing a ball back and forth with a human partner. For the single-hand dribbling task, however, we were unable to achieve successful real-world deployment. This task requires substantially more precise hand--ball interaction, while the limited field of view and increased visual noise in real-world depth observations hinder accurate estimation and correction during interaction. These results suggest that the visual sim-to-real gap remains an important limiting factor for deploying the proposed framework on highly dynamic and perception-sensitive tasks.

\begin{table}[t]
\centering
\caption{Sim-to-Sim results.}
\label{tab:real_world_results}
\resizebox{\columnwidth}{!}{%
\begin{tabular}{@{}lccc@{}}
\toprule
\textbf{Method}
    & \multicolumn{3}{c}{\textbf{Success Rate}} \\
\cmidrule(lr){2-4}
    & \shortstack{\textbf{Pick \& Place}\\\textbf{Box}}
    & \shortstack{\textbf{Catch \& Throw}\\\textbf{Ball}}
    & \shortstack{\textbf{Single-hand}\\\textbf{Dribbling}} \\

\midrule
Visual BC
    & 0/10          & 0/10          & 0/10          \\
\textbf{Visual Residual BC (Ours)}
    & \textbf{7/10} & \textbf{10/10} & \textbf{4/10} \\

\bottomrule
\end{tabular}
}
\end{table}

\section{Conclusions}

In this work, we presented CURRY, a vision-conditioned 
residual learning framework for whole-body humanoid loco-manipulation. CURRY preserves the stable motion capabilities of a proprioceptive base policy and learns visual residual corrections from the action discrepancy between the base and teacher policies. This design avoids expensive visual reinforcement learning and additional online interaction during residual learning. Experiments on three diverse loco-manipulation tasks demonstrate that CURRY consistently outperforms direct Visual BC, Visual DAgger and Visual RL. The learned policy can also be directly deployed on a Unitree G1 using onboard depth sensing, demonstrating the potential of residual learning for efficient and generalizable visual humanoid control.









\bibliographystyle{ieeetr}
\bibliography{ref}

\end{document}